\documentclass[journal]{IEEEtran}
\usepackage{caption}
\usepackage{amsmath,amssymb,amsfonts,bm}
\usepackage{algorithm,algpseudocode}
\usepackage{booktabs}
\usepackage{cite}
\usepackage{tikz}
\usepackage{array} 
\usepackage{graphicx}
\usepackage[caption=false,font=footnotesize]{subfig}

\usepackage{booktabs}
\usepackage{pgfplots}
\usepgfplotslibrary{groupplots}
\pgfplotsset{compat=1.18}

\usepackage{graphicx}
\usepackage{url}

\usetikzlibrary{arrows.meta,positioning}

\begin{document}

\title{Dual Encoder Vision Language Model for Transductive Zero-shot Land Usage Classification}

\author{Aditya Panda,
        Usha K H, Vivekananda Hazra, Laxmi S and~Rakshith K N
\thanks{The authors are with the CSIR National Institute of Data Science and AI, India.}}

\markboth{Manuscript currently under review.}
{Author \MakeLowercase{\textit{et al.}}: Label-Free Zero-Shot LULC Classification of Sentinel-2 Imagery}

\maketitle

\begin{abstract}
Land use and land cover (LULC) maps describe the physical cover of the Earth's surface, such as forests, croplands, and water bodies, and how the land is used. Supervised classifiers perform well but need large annotated datasets that are costly to collect and transfer poorly across regions. Vision-language models (VLMs) such as CLIP avoid labels by matching each image to the closest textual class description, but face two obstacles in LULC classification. First, CLIP is pretrained mainly on ground-level photographs, whereas satellite tiles depict scenes from directly above. Second, zero-shot LULC classifiers usually label each tile independently, ignoring the thousands of unlabelled tiles available when a region is mapped. We propose a dual encoder based transductive zero-shot framework that addresses both. A satellite image encoder is trained contrastively to match a frozen CLIP encoder on co-located ground photographs. After training, both encoders' class scores are fused, so that the satellite image encoder contributes overhead-scene knowledge while the ground image encoder preserves CLIP's image-text alignment. Predictions are then propagated over a nearest-neighbour graph of all tiles whose strong edges require both encoders to agree, and lightweight adapters are used to reshape the features to separate difficult to classify classes. We evaluate the proposed approach on EuroSAT and BigEarthNet in both the inductive and transductive settings, where it outperforms the compared methods.
\end{abstract}

\section{Introduction}
\label{sec:introduction}

\IEEEPARstart{L}{and} use and land cover (LULC) maps describe the physical cover of the Earth's surface and the purposes for which the land is used, such as forests, croplands, water bodies, etc.~\cite{tomaselli2013translating}. Applications of LULC maps are diverse, spanning agricultural monitoring, urban planning, and deforestation tracking. Supervised classifiers achieve strong performance in LULC classification~\cite{alshari2021development}. However, their reliance on large annotated datasets~\cite{alshari2021development} is a major limitation. Acquiring these annotations is time-consuming and expensive, and labels collected in one region often generalise poorly to other regions. To overcome this dependence on annotated data, we propose a label-efficient LULC classification approach using vision-language models (VLMs)~\cite{radford2021learning}. By leveraging the pre-trained knowledge in VLMs acquired from pre-training on millions of image-caption pairs, we classify LULC imagery without any labelled training examples. Our proposed model embeds images and text in a shared space, and each image can be assigned to the class whose textual features lie closest to it.

However, utilising VLMs for LULC classification faces two challenges. First, CLIP~\cite{radford2021clip} was trained mainly on ground-level photographs. On the other hand, a satellite tile shows a scene from directly above, a viewpoint that is rare in the pre-training of VLMs~\cite {radford2021clip}. So, prior works mainly fine-tune CLIP on remote-sensing image-caption training data~\cite{liu2024remoteclip,zhang2024rs5m,wang2024skyscript}. In this work, following~\cite{jain2025senclip}, we train our model using ground-level images and corresponding satellite tiles in the same location. Second, zero-shot LULC classification is usually evaluated in the \textit{inductive} setting in the existing work~\cite{liu2024remoteclip,jain2025senclip}. In the \textit{inductive} setting, each image is classified independently by comparing its embedding with the class text embeddings. This setting follows standard VLMs benchmarking, but it does not reflect how LULC maps are produced. An LULC map covers a large region, so thousands of unlabelled tiles are produced from the same region, yet inductive inference ignores them. We therefore adopt the \emph{transductive} setting~\cite{wan2019transductive}, in which the classifier receives the whole collection of unlabelled tiles and labels them jointly.

The proposed zero-shot LULC classification framework tackles the semantic gap between satellite images and ground images with cross-modal adaptation. To bridge the modality gap, a frozen CLIP image encoder encodes ground-level images. Also, a satellite image encoder is trained contrastively to match the ground image encoder's features at the same locations. As reported in prior work, cross-modal adaptation erodes part of CLIP's existing image-text alignment~\cite{goyal2023finetune,wortsman2022robust}. We therefore retain both encoders and fuse their class scores. In this way, the satellite image encoder contributes satellite-specific features while the ground image encoder preserves the existing CLIP alignment. To exploit the unlabelled data, we then perform label propagation~\cite{iscen2019label} over a $k$-nearest-neighbour graph of all test images~\cite{iscen2019label}, so that confident predictions spread to their neighbours. Additionally, we fit lightweight adapters~\cite{gao2024clipadapter} to better recognise the confusing classes. Our approach reports effective results on the EuroSAT and BigEarthNet benchmarks. The main contributions of our work are summarised as follows,

\begin{enumerate}
\item A dual-encoder based VLM model is proposed for zero-shot classification of LULC maps.
\item A label propagation framework is proposed for better performance under the transductive setting.
\item Adapters are proposed to better recognise the confusing classes.
\end{enumerate}

The remainder of this paper is organised as follows. Section~\ref{sec:related} reviews related work. Section~\ref{sec:methodology} describes the proposed framework, Section~\ref{sec:experiments} presents the results and Section~\ref{sec:conclusion} concludes the paper.

\section{Related Work}\label{sec:related}

\textit{VLMs for LULC Classification.} Early zero-shot scene classifiers in remote sensing (RS) projected image features onto word-embedding or attribute spaces learned from seen classes~\cite{li2019zero,sumbul2018fine}, so their transfer was bounded by hand-crafted semantics. CLIP~\cite{radford2021learning} removed this bottleneck by aligning image and text encoders on web-scale image-text pairs, allowing any class to be scored against a textual prompt. The pre-training data of VLM~\cite{radford2021clip}, however, rarely show scenes from directly above. The commonly used approach fine-tunes CLIP on additional RS image-caption corpora, as in RemoteCLIP~\cite{liu2024remoteclip}, GeoRSCLIP~\cite{zhang2024rs5m} and SkyCLIP~\cite{wang2024skyscript}. GRAFT~\cite{mall2024remote} and SenCLIP~\cite{jain2025senclip} avoid captions altogether by training a satellite image encoder to match the CLIP embeddings of co-located, geo-tagged ground photographs, and SenCLIP thereby improves zero-shot LULC mapping on Sentinel-2. All these models, however, replace the pretrained image encoder with an adapted one. Fine-tuning is known to distort pretrained features and to reduce robustness outside the fine-tuning distribution~\cite{goyal2023finetune}; WiSE-FT~\cite{wortsman2022robust} recovers part of this loss by interpolating fine-tuned and zero-shot weights, but merges the two models into one, so their disagreement can no longer be observed image by image. Moreover, all of them are evaluated inductively, one tile at a time. Our framework instead keeps the ground-aligned satellite image encoder and the original CLIP as two separate views, scored against the same frozen text encoder, and exploits their agreement across the whole tile collection.

\textit{Transductive Zero-Shot Learning.} Classic transductive ZSL used unlabelled target data to reduce the projection domain shift between seen and unseen classes~\cite{fu2015transductive,kodirov2015unsupervised}. With CLIP, transduction became training-free: TransCLIP~\cite{zanella2024transclip} jointly infers the labels of a test batch with a Laplacian-regularised Gaussian-mixture objective anchored to the text predictions. Label-free test-time adaptation does update the model, but either one image at a time~\cite{shu2022test} or by self-training a single model on its own pseudo-labels~\cite{mirza2023lafter,hu2024reclip}. In contrast, we use a residual adapters~\cite{gao2024clipadapter} based approach in this work.

\begin{figure*}[t]
    \centering
    \includegraphics[width=0.85\linewidth]{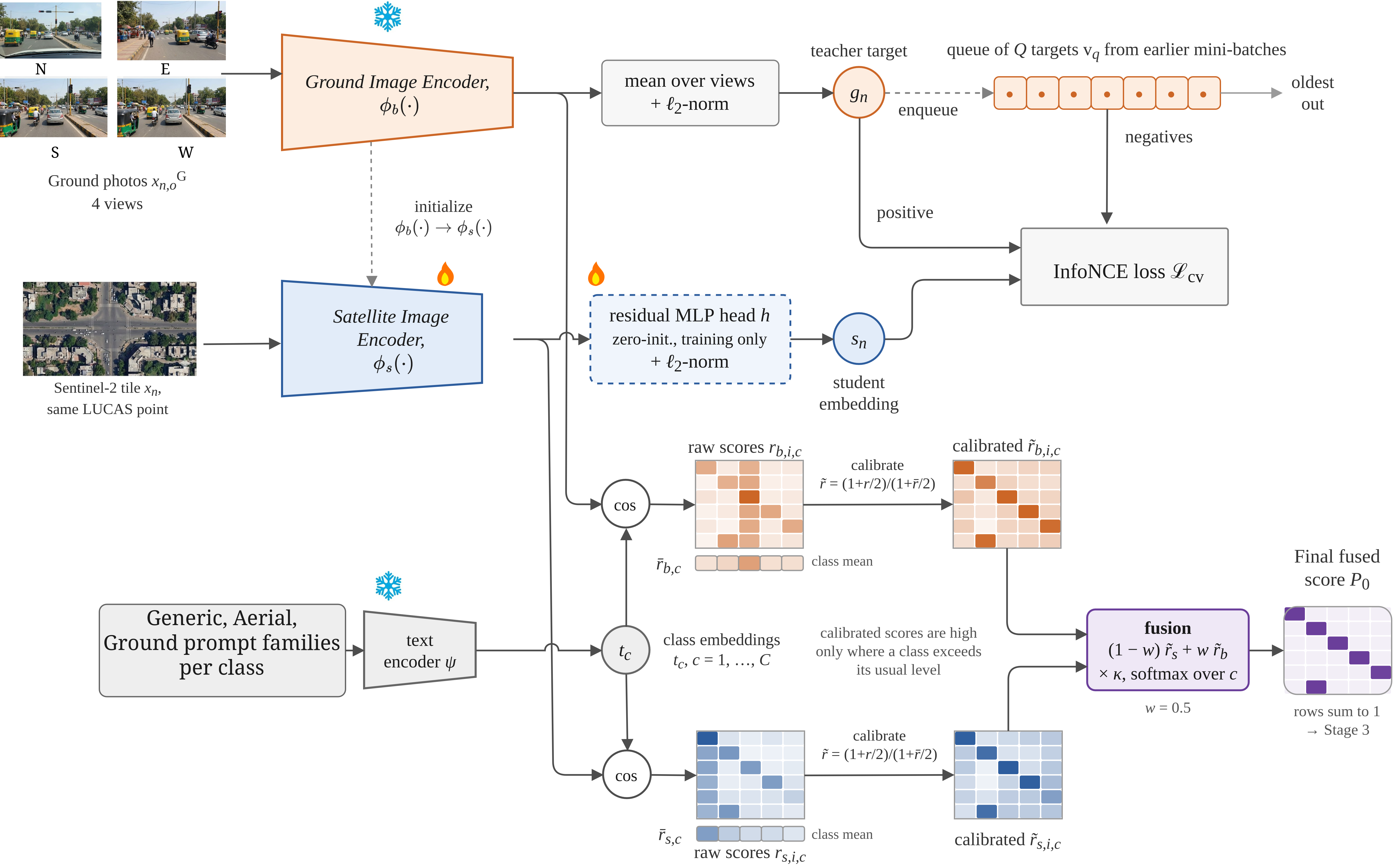}
    \caption{Overview of the proposed framework. }
    \label{fig:architecture}
\end{figure*}

\section{Methodology}\label{sec:methodology}

\textit{Problem formulation.} Let $\mathcal{U}=\{x_i\}_{i=1}^{N}$ be an unlabelled collection of $N$ Sentinel-2 tiles~\cite{karra2021global} covering a region, where each tile $x_i\in\mathbb{R}^{H\times W\times 3}$ is an RGB image. The $C$ LULC classes are known through their class names. The objective of Zero-Shot LULC classification is to train a deep learning model where tiles are not labelled. In the \textit{inductive setting} of standard VLM benchmarks~\cite{liu2024remoteclip,jain2025senclip}, each tile is classified on its own. In LULC mapping, however, all tiles of the region are available at once. The \textit{transductive setting}~\cite{wan2019transductive} is therefore adopted, in which a model $F(\cdot)$ labels the whole collection jointly, $Z=F(\mathcal{U})$, so that the prediction for each tile can draw on all other tiles.

\subsection{Cross-View Alignment Using Dual Image Encoders}
Following SenCLIP~\cite{jain2025senclip}, each training tile $x_i$ is paired with the four ground photographs $\{x_{i,o}^{G}\}_{o=1}^{4}$ taken by the Land Use/Cover Area frame Survey (LUCAS)~\cite{orgiazzi2018lucas} at the same point. Two image encoders are used (Fig.~\ref{fig:architecture}): a \textit{ground image encoder} $\phi_b$, which is the original CLIP image encoder~\cite{radford2021clip} and stays frozen, and a \textit{satellite image encoder} $\phi_s$, initialised with the same CLIP weights.

The ground image encoder embeds the four photographs, and their normalised mean $g_i=\operatorname{norm}\big(\frac{1}{4}\sum_{o}\phi_b(x_{i,o}^{G})\big)\in\mathbb{R}^{D}$ serves as the ground feature of tile $i$. The satellite image encoder gives the satellite feature $s_i=\phi_s(x_i)$. Only the last transformer block, the final layer normalisation and the projection of $\phi_s$ are trained, so that each satellite tile moves close to its own ground feature and away from those of other locations. To this end, an InfoNCE loss~\cite{he2020momentum} is minimised against a queue $\{\nu_q\}_{q=1}^{Q}$ of $Q$ ground features from earlier mini-batches:
\begin{equation}
    \mathcal{L}_{\mathrm{cv}}=-\frac{1}{B}\sum_{i=1}^{B}
    \log\frac{e^{s_i^{\mathsf T}g_i/\tau}}
    {e^{s_i^{\mathsf T}g_i/\tau}+\sum_{q=1}^{Q}e^{s_i^{\mathsf T}\nu_q/\tau}},
    \label{eq:infonce}
\end{equation}
where $B$ is the batch size and $\tau$ is a temperature. 

\emph{Preserving text compatibility:} The image text alignment in the CLIP encoder plays an important role in the effective performance of VLMs. In ZSL LULC, unseen classes may be defined at test time by the frozen text encoder; the \textit{satellite image encoder} must stay aligned in the same embedding space as the text encoder $\psi_{text}(\cdot)$. Thus, we propose to avoid the fine-tuned \textit{satellite image encoder} drifting away from the image-text alignment of the CLIP encoder. So every trainable pre-trained weight matrix $\theta_p\subset\theta$ is anchored to its initial value $\theta_p^{(0)}$ by a penalty towards the starting point~\cite{xuhong2018explicit}. Thus, the optimiser update is represented as follows,
\begin{equation}
    \theta_p\leftarrow\theta_p-\eta\lambda_{\mathrm{sp}}\big(\theta_p-\theta_p^{(0)}\big),
    \label{eq:l2sp}
\end{equation}
where $\eta$ is the current learning rate and $\lambda_{\mathrm{sp}}$ is the anchoring strength. Each step thus shrinks the displacement from the pre-trained weights by the factor $1-\eta\lambda_{\mathrm{sp}}$.

\subsection{Dual-Encoder Score Fusion}
To evaluate the compatibility of the image features with the text features, we next obtain the text features of each class. Each class is described by prompts in three prompt families: the Generic, Aerial and Ground sets of~\cite{jain2025senclip}. Each prompt is passed through the text encoder, $\psi_{text}(\cdot)$, to obtain the corresponding text features. Prompt embeddings of each class-specific prompt are averaged to obtain the class text embedding $t_c$. The \textit{raw score} of tile $x_i$ for class $c$ under encoder $m$ is the cosine similarity $r_{m,i,c}=(m_i)^\top t_c$, $m\in\{{g},{s}\}$.

\textit{Calibration.} However, the raw scores obtained above are biased as follows. A class whose descriptions lie close to the typical satellite embedding scores high on almost every tile and would be predicted throughout the region. Each raw score is therefore normalised by its \emph{class-mean score} $\bar r_{m,c}$ over the collection, giving the \emph{calibrated score} $\tilde r_{m,i,c}$,
\begin{equation}
\tilde r_{m,i,c}=\frac{1+r_{m,i,c}/2}{1+\bar r_{m,c}/2},\qquad
\bar r_{m,c}=\frac{1}{N}\sum_{j=1}^{N} r_{m,j,c}.
\label{eq:calib}
\end{equation}

The calibrated scores of the two encoders ($gie$ and $sie$) are fused into the prior $P_0\in[0,1]^{N\times C}$:
\begin{equation}
P_{i,c}=\operatorname{softmax}\!\Big(\kappa\big[(1-w)\,\tilde r_{sie,i,c}+w\,\tilde r_{gie,i,c}\big]\Big),
\label{eq:fusion}
\end{equation}
where $\kappa$ is the temperature parameter and $w=0.5$. The fused prior is thus high for a class only if both $gie$ and $sie$ agrees.

\subsection{Transductive Setup through Label Propagation}\label{sec:stage3}
Tiles that look alike are likely to belong to the same class; thus their predictions should agree. In this section, we link similar tiles in a graph and let their predictions correct one another, while keeping each tile close to its own text-based prediction. Each tile is represented by the joint view $v_i=\frac{1}{\sqrt{2}}[s_i;g_i]\in\mathbb{R}^{2d}$, where $[\cdot\,;\cdot]$ denotes concatenation and the factor $1/\sqrt{2}$ keeps $v_i$ unit-norm. The similarity of two tiles is then the average of the two encoders' cosine similarities,
\begin{equation}
v_i^\top v_j=\tfrac12\big((s_i)^\top s_j+(g_i)^\top g_j\big).
\label{eq:joint}
\end{equation}
Two tiles are therefore strongly linked only if both encoders find them similar. Each tile is linked to its $k$ nearest neighbors $\mathcal{N}_k(i)$ with weight $a_{ij}=[v_i^\top v_j]_+$ for $j\in\mathcal{N}_k(i)$ and $a_{ij}=0$ otherwise, where $[\cdot]_+=\max(\cdot,0)$~\cite{iscen2019label}. The weight matrix $A=[a_{ij}]$ is made symmetric, $\bar A=\frac12(A+A^\top)\in\mathbb{R}^{N\times N}$, and normalised as $S=D^{-1/2}\bar A D^{-1/2}$, where $D$ is the diagonal degree matrix of $\bar A$. 

\textit{Label propagation.} Each tile's prediction is iteratively replaced by a mix of its neighbours' scores and its own score~\cite{iscen2019label}:
\begin{equation}
Z^{(t+1)}=\alpha S Z^{(t)}+(1-\alpha)P_0,\qquad Z^{(0)}=P_0,
\label{eq:lp}
\end{equation}
where $t$ is the iteration index and $\alpha\in(0,1)$.

\subsection{Label-Free Test-Time Adaptation}\label{subsec:test_time}

When different classes share the same neighbourhoods, relabelling alone cannot separate them. In this section, we adapt the features at inference time using adapters, as explained next.

\subsubsection{Confident Pseudo-Labels}
Let $Z$ be the output of the label propagation stage. Each tile receives the pseudo-label $\hat y_i=\arg\max_c Z_{i,c}$. Some pseudo-labels are wrong, so only the most reliable are kept. For each class $c$, we retain the $\lceil n_c/2\rceil$ tiles with the highest confidence $\max_{c'}Z_{i,c'}$ among the $n_c$ tiles assigned to it. These tiles form the fitting set $\mathcal{I}_{\mathrm{conf}}$. 

\subsubsection{Per-Encoder Residual Adapters}
An adapter is a small two-layer network that adds a learned correction to a feature vector~\cite{gao2024clipadapter}. Each encoder receives its own adapter, which maps the $D$-dimensional feature to $D/4$ dimensions and back, $A_s(s_i)=W_s^{\mathrm{up}}\operatorname{ReLU}(W_s^{\mathrm{dn}}s_i)$ and likewise $A_b(\cdot)$ (biases omitted). The adapted features are
\begin{equation}
    s_i'=\operatorname{norm}\big((1-\alpha_r)s_i+\alpha_r A_s(s_i)\big),\quad
    b_i'=\operatorname{norm}\big((1-\alpha_r)b_i+\alpha_r A_b(b_i)\big).
    \label{eq:dual_adapters}
\end{equation}
The output layer of each adapter is initialised to zero, so $s_i'=s_i$ and $b_i'=b_i$ at the start.

\subsubsection{Class Prototypes and Experts}\label{subsubsec:prototypes}
Each encoder $m\in\{s,b\}$ also has a learnable prototype $\mu_{m,c}\in\mathbb{R}^{D}$ per class in its image-feature space, initialised as the soft class mean over all $N$ tiles:
\begin{equation}
    \mu_{s,c}^{(0)}=\operatorname{norm}\Big(\textstyle\sum_{i=1}^{N}Z_{i,c}\,s_i\Big),\quad
    \mu_{b,c}^{(0)}=\operatorname{norm}\Big(\textstyle\sum_{i=1}^{N}Z_{i,c}\,b_i\Big).
    \label{eq:prototype_init}
\end{equation}
Prototypes are normalised whenever used, so only their direction is learned. Each adapted encoder acts as an \emph{expert} that scores class $c$ by its fixed calibrated text score $\tilde{r}_{m,i,c}$ \eqref{eq:calib} plus a learned cosine similarity to $\mu_{m,c}$. The experts are fused with the weights of \eqref{eq:fusion}:
\begin{equation}
\begin{aligned}
    L_{i,c}={}&(1-w)\big(T\tilde{x}_{s,i,c}+\sigma_p\,s_i'^{\mathsf T}\operatorname{norm}(\mu_{s,c})\big)\\
    &+w\big(T\tilde{x}_{b,i,c}+\sigma_p\,b_i'^{\mathsf T}\operatorname{norm}(\mu_{b,c})\big),
\end{aligned}
\label{eq:dual_expert_logits}
\end{equation}
where $T$ and $\sigma_p$ are fixed scales.

\subsubsection{Test-Time Training}
At inference, the adapters and prototypes are trained jointly on the collection being classified, by minimising the label-smoothed cross-entropy over the confident tiles:
\begin{equation}
\begin{gathered}
    \mathcal{L}_{\mathrm{ad}}=-\frac{1}{|\mathcal{I}_{\mathrm{conf}}|}\sum_{i\in\mathcal{I}_{\mathrm{conf}}}\sum_{c=1}^{C}\tilde y_{i,c}\log\frac{e^{L_{i,c}}}{\sum_{c'}e^{L_{i,c'}}},\\
    \tilde y_{i,c}=(1-\epsilon)\,\mathbb{I}[c=\hat y_i]+\epsilon/C,
\end{gathered}
\label{eq:adapter_loss}
\end{equation}
where $\epsilon$ is the smoothing factor. Training runs for a fixed number of steps, since no labels are available for early stopping. The adapter prediction $P_{\mathrm{ad}}=\operatorname{softmax}(L)$ is combined with the prior:
\begin{equation}
    P_{\beta,i,:}=\operatorname{softmax}\big((1-\beta)\log P_{0,i,:}+\beta\log P_{\mathrm{ad},i,:}\big).
    \label{eq:geometric_fusion}
\end{equation}

\section{Experimental Study}\label{sec:experiments}
\textit{Datasets.} Stage~1 is trained on Sen2LUCAS~\cite{jain2025senclip}, which pairs Sentinel-2 RGB tiles with the four LUCAS ground photographs~\cite{dandrimont2020lucas} of each survey point. Evaluation uses EuroSAT~\cite{helber2019eurosat} and BigEarthNet~\cite{sumbul2019bigearthnet}. A stratified 20\% of each class (5400 images) forms the tuning split, and results are reported on the remaining 21600 images. EuroSAT comprises images from 10 single-class land use/cover categories. BigEarthNet offers 19 multilabel classes. Top-1 accuracy was reported as the evaluation metric for EuroSAT, and mean average precision (mAP) was reported for BigEarthNet. 

\textit{Compared Methods. } Two groups of methods are compared. The inductive group comprises CLIP~\cite{radford2021clip}, the remote sensing VLMs RemoteCLIP~\cite{liu2024remoteclip}, GeoRSCLIP~\cite{zhang2024rs5m} and SkyCLIP~\cite{wang2024skyscript}, and SenCLIP~\cite{jain2025senclip}, as reported, as retrained with their original procedure and with their released weights. The transductive group comprises the label-free methods TransCLIP~\cite{zanella2024transclip}, RS-TransCLIP~\cite{elkhoury2025rstransclip}, ZLaP~\cite{stojnic2024zlap} and StatA~\cite{zanella2025stata}.

\textit{Implementation Details.}\label{sec:protocol} We have used CLIP ViT-B/32~\cite{radford2021clip} as the backbone of both image encoders. In Stage~1, the last transformer block, the final layer normalisation and the projection of $\phi_s$ are fine-tuned, whereas $\phi_b$ and $\psi$ are kept frozen. The training tiles are augmented with random crops of 24-64 pixels around the LUCAS point, the eight flips and rotations of $D_4$ and a brightness change of up to $\pm10\%$. The AdamW optimiser is used with learning rate $2\times10^{-5}$, 500 warm-up steps followed by a cosine schedule, and a batch size of 32, for at most four epochs. The L2-SP strength $\lambda_{\mathrm{sp}}$ to 0.5, the temperature $\tau$ in \eqref{eq:infonce} to 0.07 and the queue length to $Q=512$. The zero-shot accuracy on the tuning collection is evaluated every 1000 steps, and the best checkpoint is kept. The model is implemented using PyTorch and PyTorch Lightning on an NVIDIA A100 GPU with 80 GB of memory.

\subsection{Results}\label{sec:sota}
Results of the proposed approach as well as existing state-of-the-art algorithms on EuroSAT and BigEarthNet are shown in Table~\ref{tab:sota}. From Table~\ref{tab:sota}, the proposed approach achieves state-of-the-art results on both datasets in both the inductive and transductive settings. For a fair evaluation, SenCLIP is retrained on the same test split as ours. 

In the inductive setting, the proposed approach reports 68.88\% on EuroSAT and 39.26\% on BigEarthNet, an improvement of 2.74 and 2.02 percentage points over the existing algorithms. In the transductive setting, the proposed approach reports 90.26\% on EuroSAT, 6.17 points above the closest competitor. In general, transductive algorithms achieve inferior performance on BigEarthNet due to the multi-label nature of BigEarthNet. The closest competitors to our approach are SenCLIP~\cite{jain2025senclip}. SenCLIP classifies with the cross-view aligned encoder alone. Our approach, on the contrary, retains the satellite and ground image encoders and fuses responses from both. 

\begin{table}[!t]
\caption{Zero-shot accuracy (\%) on the EuroSAT~\cite{helber2019eurosat} and BigEarthNet~\cite{sumbul2019bigearthnet} datasets.}\label{tab:sota}
\centering
\setlength{\tabcolsep}{4pt}
\begin{tabular}{@{}lccc@{}}
\toprule
Method & EuroSAT  & BigEarthNet \\
\midrule
\multicolumn{3}{@{}l}{\emph{Inductive}} \\
CLIP~\cite{radford2021clip} & 39.41 & 18.83   \\
RemoteCLIP~\cite{liu2024remoteclip} & 48.24 & 27.88   \\
GeoRSCLIP~\cite{zhang2024rs5m} & 60.26 & 28.07  \\
SkyCLIP~\cite{wang2024skyscript} & 58.2 & 20.24  \\
SenCLIP, retrained & 66.14 & 37.24  \\
Proposed & \textbf{68.88} & \textbf{39.26}  \\\midrule
\multicolumn{3}{@{}l}{\emph{Transductive}} \\
TransCLIP~\cite{zanella2024transclip} & 75.84 & 28.37 \\
RS-TransCLIP~\cite{elkhoury2025rstransclip}& 65.88 & 27.49  \\
SenCLIP & 84.09 & 33.08 \\
Proposed & \textbf{90.26} & \textbf{40.24} \\
\midrule
\end{tabular}
\end{table}

\subsection{Ablation Studies}\label{subsec:ablation}
\begin{figure}[t]
    \centering
    \includegraphics[width=0.75\columnwidth]{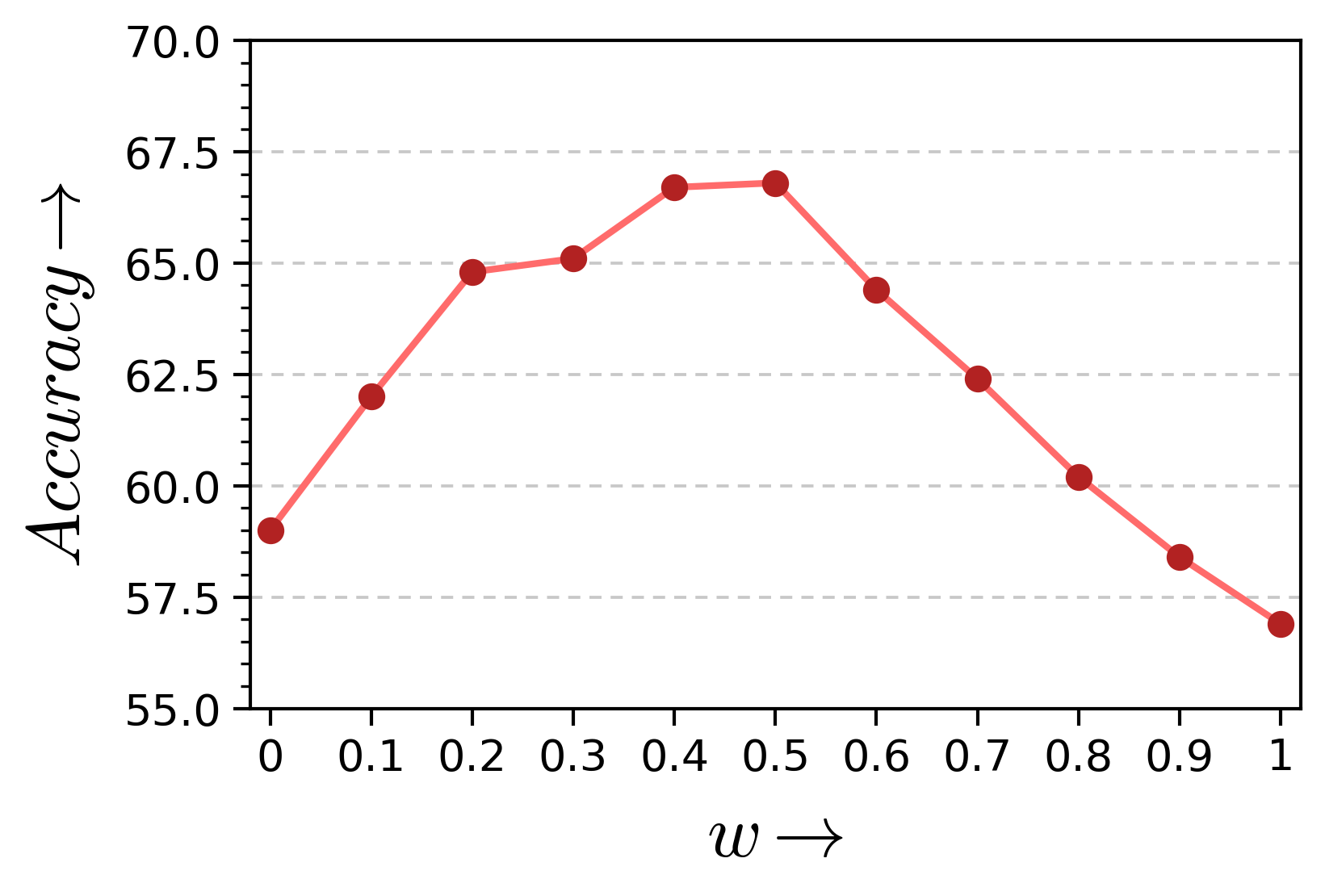}
    \caption{Accuracy versus the fusion weight. }
    \label{fig:abl_weight}
\end{figure}

\begin{figure}[t]
    \centering
    \includegraphics[width=0.85\columnwidth]{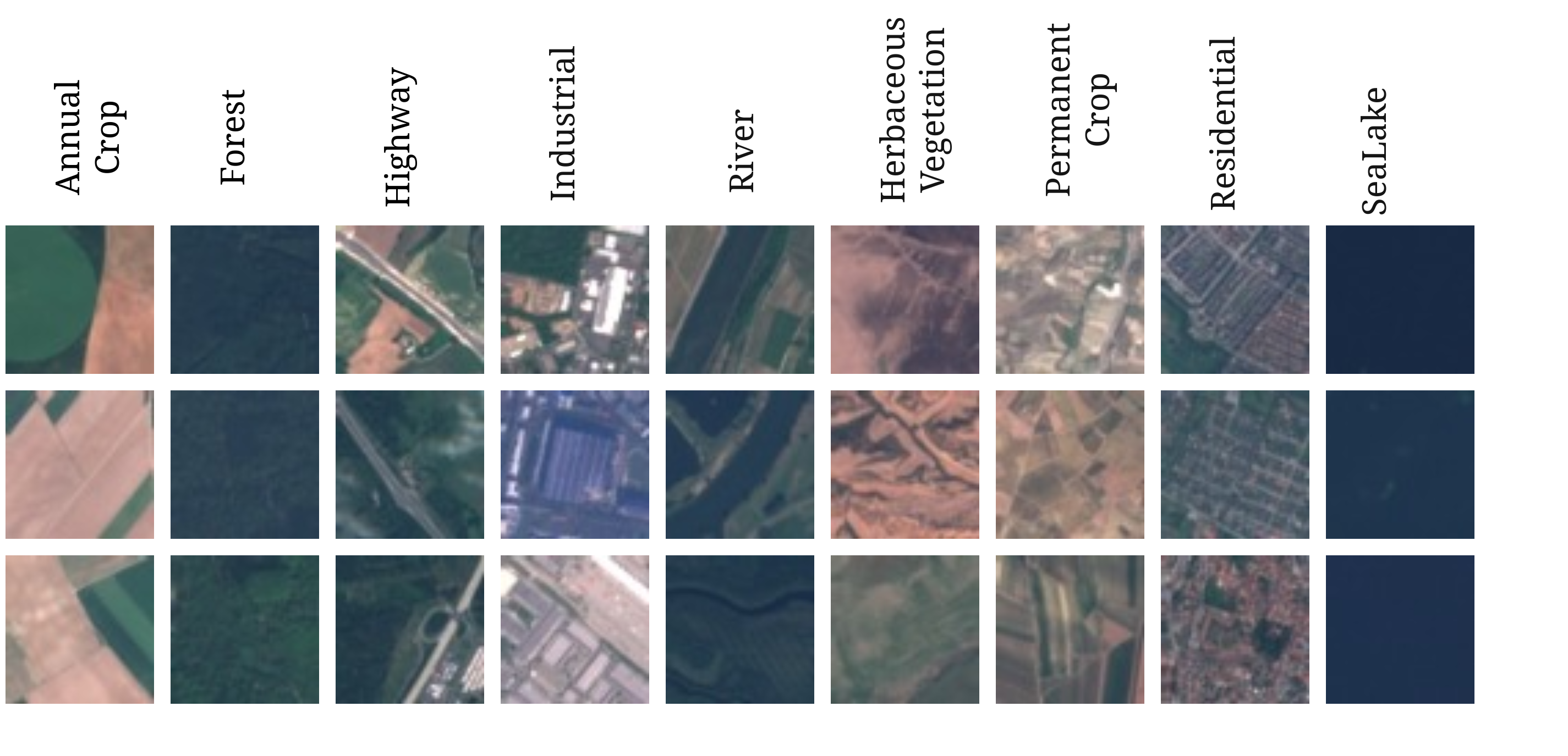}
    \caption{Qualitative image retrieval results of our model on the EuroSAT dataset.}
    \label{fig:retrieval}
\end{figure}

\subsubsection{Ablation study on the fusion weight}
The variation of accuracy on EuroSAT with respect to variation in $w$ (see \eqref{eq:fusion}) is shown in Fig. \ref{fig:abl_weight}. The optimal value of $w$ is observed around $w=0.5$. In \eqref{eq:fusion}, $w=0$ corresponds to output only from the satellite image encoder. Similarly, $w=1$ corresponds to the ground image encoder. The variability in Fig. \ref{fig:abl_weight} confirms that the encoders are complementary. 

\subsubsection{Ablation study on the effect of preserving text compatibility}
Here we analyse the effect of preserving text compatibility as explained in \eqref{eq:l2sp}. Without anchoring ($\lambda_{\mathrm{sp}}=0$), the satellite image encoder drifts from the ground image encoder, i.e. CLIP and reports an accuracy of 65.2\% on the EuroSAT dataset. With $\lambda_{\mathrm{sp}}=0.5$, our approach report the highest results of 68.88\%. Thus, our approach is able to preserve the image alignment in CLIP.

\section{Conclusion}\label{sec:conclusion}
This paper presented a label-free transductive framework for a zero-shot LULC classifier with three components: a dual-encoder VLM, a label propagation approach and per-encoder test-time adapters. In this work, we have only considered RGB bands of the Sentinel data. In future, we shall attempt to improve our model by including data from other sensors, such as the NIR band.

\bibliographystyle{IEEEtran}
\bibliography{refs}

@article{helber2019eurosat,
  author  = {Helber, Patrick and Bischke, Benjamin and Dengel, Andreas and Borth, Damian},
  title   = {{EuroSAT}: A novel dataset and deep learning benchmark for land use and land cover classification},
  journal = {IEEE J. Sel. Topics Appl. Earth Observ. Remote Sens.},
  volume  = {12},
  number  = {7},
  pages   = {2217--2226},
  year    = {2019}
}

@article{dandrimont2020lucas,
  author  = {d'Andrimont, Rapha{\"e}l and others},
  title   = {Harmonised {LUCAS} in-situ land cover and use database for field surveys from 2006 to 2018 in the {European Union}},
  journal = {Sci. Data},
  volume  = {7},
  pages   = {352},
  year    = {2020}
}

@inproceedings{sumbul2019bigearthnet,
  author    = {Sumbul, Gencer and Charfuelan, Marcela and Demir, Beg{\"u}m and Markl, Volker},
  title     = {{BigEarthNet}: A large-scale benchmark archive for remote sensing image understanding},
  booktitle = {Proc. IEEE Int. Geosci. Remote Sens. Symp. (IGARSS)},
  pages     = {5901--5904},
  year      = {2019}
}

@inproceedings{radford2021clip,
  author    = {Radford, Alec and others},
  title     = {Learning transferable visual models from natural language supervision},
  booktitle = {Proc. Int. Conf. Mach. Learn. (ICML)},
  pages     = {8748--8763},
  year      = {2021}
}

@article{liu2024remoteclip,
  author  = {Liu, Fan and others},
  title   = {{RemoteCLIP}: A vision language foundation model for remote sensing},
  journal = {IEEE Trans. Geosci. Remote Sens.},
  volume  = {62},
  year    = {2024}
}

@article{zhang2024rs5m,
  author  = {Zhang, Zilun and Zhao, Tiancheng and Guo, Yulong and Yin, Jianwei},
  title   = {{RS5M} and {GeoRSCLIP}: A large-scale vision-language dataset and a large vision-language model for remote sensing},
  journal = {IEEE Trans. Geosci. Remote Sens.},
  volume  = {62},
  pages   = {1--23},
  year    = {2024}
}

@inproceedings{wang2024skyscript,
  author    = {Wang, Zhecheng and Prabha, Rajanie and Huang, Tianyuan and Wu, Jiajun and Rajagopal, Ram},
  title     = {{SkyScript}: A large and semantically diverse vision-language dataset for remote sensing},
  booktitle = {Proc. AAAI Conf. Artif. Intell.},
  year      = {2024}
}

@inproceedings{jain2025senclip,
  author    = {Jain, Pallavi and Ienco, Dino and Interdonato, Roberto and Berchoux, Tristan and Marcos, Diego},
  title     = {{SenCLIP}: Enhancing zero-shot land-use mapping for {Sentinel-2} with ground-level prompting},
  booktitle = {Proc. IEEE/CVF Winter Conf. Appl. Comput. Vis. (WACV)},
  year      = {2025}
}

@article{gao2024clipadapter,
  author  = {Gao, Peng and others},
  title   = {{CLIP-Adapter}: Better vision-language models with feature adapters},
  journal = {Int. J. Comput. Vis.},
  volume  = {132},
  number  = {2},
  pages   = {581--595},
  year    = {2024}
}

@inproceedings{zanella2024transclip,
  author    = {Zanella, Maxime and G{\'e}rin, Beno{\^\i}t and Ben Ayed, Ismail},
  title     = {Boosting vision-language models with transduction},
  booktitle = {Proc. Adv. Neural Inf. Process. Syst. (NeurIPS)},
  year      = {2024}
}

@inproceedings{elkhoury2025rstransclip,
  author    = {El Khoury, Karim and others},
  title     = {Enhancing remote sensing vision-language models for zero-shot scene classification},
  booktitle = {Proc. IEEE Int. Conf. Acoust., Speech, Signal Process. (ICASSP)},
  year      = {2025}
}

@inproceedings{stojnic2024zlap,
  author    = {Stojni{\'c}, Vladan and Kalantidis, Yannis and Tolias, Giorgos},
  title     = {Label propagation for zero-shot classification with vision-language models},
  booktitle = {Proc. IEEE/CVF Conf. Comput. Vis. Pattern Recognit. (CVPR)},
  year      = {2024}
}

@inproceedings{zanella2025stata,
  author    = {Zanella, Maxime and Fuchs, Cl{\'e}ment and De Vleeschouwer, Christophe and Ben Ayed, Ismail},
  title     = {Realistic test-time adaptation of vision-language models},
  booktitle = {Proc. IEEE/CVF Conf. Comput. Vis. Pattern Recognit. (CVPR)},
  year      = {2025}
}

@article{tomaselli2013translating,
  title={Translating land cover/land use classifications to habitat taxonomies for landscape monitoring: a Mediterranean assessment},
  author={Tomaselli, Valeria and Dimopoulos, Panayotis and Marangi, Carmela and Kallimanis, Athanasios S and Adamo, Maria and Tarantino, Cristina and Panitsa, Maria and Terzi, Massimo and Veronico, Giuseppe and Lovergine, Francesco and others},
  journal={Landscape Ecology},
  volume={28},
  number={5},
  pages={905--930},
  year={2013},
  publisher={Springer}
}

@article{alshari2021development,
  title={Development of classification system for LULC using remote sensing and GIS},
  author={Alshari, Eman A and Gawali, Bharti W},
  journal={Global transitions proceedings},
  volume={2},
  number={1},
  pages={8--17},
  year={2021},
  publisher={Elsevier}
}

@article{radford2021learning,
  title={Learning transferable visual models from natural language supervision},
  author={Radford, A},
  journal={arXiv preprint arXiv:2103.00020},
  year={2021}
}

@inproceedings{mall2024remote,
  author    = {Mall, Utkarsh and Phoo, Cheng Perng and Liu, Meilin Kelsey and Vondrick, Carl and Hariharan, Bharath and Bala, Kavita},
  title     = {Remote Sensing Vision-Language Foundation Models without Annotations via Ground Remote Alignment},
  booktitle = {Proc. Int. Conf. Learn. Represent. (ICLR)},
  year      = {2024},
  note      = {arXiv:2312.06960; no page numbers or DOI}
}

@article{fu2015transductive,
  author  = {Fu, Yanwei and Hospedales, Timothy M. and Xiang, Tao and Gong, Shaogang},
  title   = {Transductive Multi-View Zero-Shot Learning},
  journal = {IEEE Trans. Pattern Anal. Mach. Intell.},
  volume  = {37},
  number  = {11},
  pages   = {2332--2345},
  year    = {2015},
  doi     = {10.1109/TPAMI.2015.2408354}
}

@inproceedings{kodirov2015unsupervised,
  author    = {Kodirov, Elyor and Xiang, Tao and Fu, Zhenyong and Gong, Shaogang},
  title     = {Unsupervised Domain Adaptation for Zero-Shot Learning},
  booktitle = {Proc. IEEE Int. Conf. Comput. Vis. (ICCV)},
  pages     = {2452--2460},
  year      = {2015},
  doi       = {10.1109/ICCV.2015.282}
}

@inproceedings{wan2019transductive,
  author    = {Wan, Ziyu and Chen, Dongdong and Li, Yan and Yan, Xingguang and Zhang, Junge and Yu, Yizhou and Liao, Jing},
  title     = {Transductive Zero-Shot Learning with Visual Structure Constraint},
  booktitle = {Proc. Adv. Neural Inf. Process. Syst. (NeurIPS)},
  volume    = {32},
  pages     = {9972--9982},
  year      = {2019}
}

@mastersthesis{sumbul2018fine,
  title={Fine-grained object recognition in remote sensing imagery},
  author={S{\"u}mb{\"u}l, Gencer},
  year={2018},
  school={Bilkent Universitesi (Turkey)}
}

@inproceedings{li2019zero,
  title={From zero-shot learning to cold-start recommendation},
  author={Li, Jingjing and Jing, Mengmeng and Lu, Ke and Zhu, Lei and Yang, Yang and Huang, Zi},
  booktitle={Proceedings of the AAAI conference on artificial intelligence},
  volume={33},
  number={01},
  pages={4189--4196},
  year={2019}
}

@inproceedings{mirza2023lafter,
  author    = {Mirza, M. Jehanzeb and Karlinsky, Leonid and Lin, Wei and Kozinski, Mateusz and Possegger, Horst and Feris, Rogerio and Bischof, Horst},
  title     = {{LaFTer}: Label-Free Tuning of Zero-Shot Classifier Using Language and Unlabeled Image Collections},
  booktitle = {Proc. Adv. Neural Inf. Process. Syst. (NeurIPS)},
  volume    = {36},
  pages     = {5765--5777},
  year      = {2023},
  doi       = {10.52202/075280-0252},
  note      = {Pages taken from a citing paper; confirm against proceedings.neurips.cc}
}

@inproceedings{hu2024reclip,
  author    = {Hu, Xuefeng and Zhang, Ke and Xia, Lu and Chen, Albert and Luo, Jiajia and Sun, Yuyin and Wang, Ken and Qiao, Nan and Zeng, Xiao and Sun, Min and Kuo, Cheng-Hao and Nevatia, Ram},
  title     = {{ReCLIP}: Refine Contrastive Language Image Pre-Training with Source Free Domain Adaptation},
  booktitle = {Proc. IEEE/CVF Winter Conf. Appl. Comput. Vis. (WACV)},
  pages     = {2982--2991},
  year      = {2024},
  doi       = {10.1109/WACV57701.2024.00297},
  note      = {IEEE pages; CVF open access lists pp. 2994--3003}
}

@inproceedings{karra2021global,
  title={Global land use/land cover with Sentinel 2 and deep learning},
  author={Karra, Krishna and Kontgis, Caitlin and Statman-Weil, Zoe and Mazzariello, Joseph C and Mathis, Mark and Brumby, Steven P},
  booktitle={2021 IEEE international geoscience and remote sensing symposium IGARSS},
  pages={4704--4707},
  year={2021},
  organization={IEEE}
}

@article{orgiazzi2018lucas,
  title={LUCAS Soil, the largest expandable soil dataset for Europe: a review},
  author={Orgiazzi, Alberto and Ballabio, Cristiano and Panagos, Panagiotis and Jones, Arwyn and Fern{\'a}ndez-Ugalde, Oihane},
  journal={European Journal of Soil Science},
  volume={69},
  number={1},
  pages={140--153},
  year={2018},
  publisher={Wiley Online Library}
}

@inproceedings{he2020momentum,
  title={Momentum contrast for unsupervised visual representation learning},
  author={He, Kaiming and Fan, Haoqi and Wu, Yuxin and Xie, Saining and Girshick, Ross},
  booktitle={2020 IEEE/CVF conference on computer vision and pattern recognition (CVPR)},
  pages={9726--9735},
  year={2020},
  organization={IEEE}
}

@inproceedings{goyal2023finetune,
  title={Finetune like you pretrain: Improved finetuning of zero-shot vision models},
  author={Goyal, Sachin and Kumar, Ananya and Garg, Sankalp and Kolter, Zico and Raghunathan, Aditi},
  booktitle={2023 IEEE/CVF Conference on Computer Vision and Pattern Recognition (CVPR)},
  pages={19338--19347},
  year={2023},
  organization={IEEE}
}

@inproceedings{wortsman2022robust,
  title={Robust fine-tuning of zero-shot models},
  author={Wortsman, Mitchell and Ilharco, Gabriel and Kim, Jong Wook and Li, Mike and Kornblith, Simon and Roelofs, Rebecca and Lopes, Raphael Gontijo and Hajishirzi, Hannaneh and Farhadi, Ali and Namkoong, Hongseok and others},
  booktitle={2022 IEEE/CVF Conference on Computer Vision and Pattern Recognition (CVPR)},
  pages={7949--7961},
  year={2022},
  organization={IEEE}
}

@inproceedings{iscen2019label,
  title={Label propagation for deep semi-supervised learning},
  author={Iscen, Ahmet and Tolias, Giorgos and Avrithis, Yannis and Chum, Ondrej},
  booktitle={2019 IEEE/CVF Conference on Computer Vision and Pattern Recognition (CVPR)},
  pages={5065--5074},
  year={2019},
  organization={IEEE}
}

@article{shu2022test,
  title={Test-time prompt tuning for zero-shot generalization in vision-language models},
  author={Shu, Manli and Nie, Weili and Huang, De-An and Yu, Zhiding and Goldstein, Tom and Anandkumar, Anima and Xiao, Chaowei},
  journal={Advances in Neural Information Processing Systems},
  volume={35},
  pages={14274--14289},
  year={2022}
}

@inproceedings{xuhong2018explicit,
  title={Explicit inductive bias for transfer learning with convolutional networks},
  author={Xuhong, LI and Grandvalet, Yves and Davoine, Franck},
  booktitle={International conference on machine learning},
  pages={2825--2834},
  year={2018},
  organization={PMLR}
}

\end{document}